\documentclass{article}

\usepackage{microtype}
\usepackage{graphicx}
\usepackage{booktabs}
\usepackage{float}
\PassOptionsToPackage{hyphens}{url}
\usepackage[hyperfootnotes=false]{hyperref}

\usepackage[preprint]{icml2027}
\hypersetup{pdfsubject={Preprint}}

\usepackage{amsmath}
\usepackage{amssymb}
\usepackage{amsthm}

\theoremstyle{plain}
\newtheorem{theorem}{Theorem}[section]
\newtheorem{proposition}[theorem]{Proposition}
\newtheorem{lemma}[theorem]{Lemma}
\theoremstyle{definition}
\newtheorem{assumption}[theorem]{Assumption}
\theoremstyle{remark}
\newtheorem{remark}[theorem]{Remark}

\newcommand{\pmsd}[2]{#1\,$\pm$\,#2}

\icmltitlerunning{Inverse Propensity Weighting for In-Context Learning}

\begin{document}

\twocolumn[
\icmltitle{Inverse Propensity Weighting for In-Context Treatment Effect Estimation}

\begin{icmlauthorlist}
\icmlauthor{Shaul Tolkowsky}{intuit}
\icmlauthor{Shon Mendelson}{intuit}
\icmlauthor{Bar Ezra Gafniel}{intuit}
\icmlauthor{Shai Ardazi}{intuit}
\icmlauthor{Ofir Ben Shoham}{intuit}
\icmlauthor{Sigalit Bechler}{intuit}
\end{icmlauthorlist}

\icmlaffiliation{intuit}{Intuit Foresight}
\icmlcorrespondingauthor{Shaul Tolkowsky}{shaul\_tolkowsky@intuit.com}
\icmlkeywords{causal inference, tabular foundation models, in-context learning}

\vskip 0.3in
]

\printAffiliationsAndNotice{}

\begin{abstract}
A tabular foundation model can estimate a treatment effect by predicting each outcome
with and without treatment. In observational data, treatment assignment can reveal
baseline risk. A model that uses treatment as a proxy for that risk can predict outcomes
accurately while misestimating the effect. We introduce \textbf{ITFM}
(Inverse Propensity Weighting for Tabular Foundation Models), a method for
selecting examples under a fixed context budget. ITFM estimates treatment
propensities on the available sample and uses inverse propensity weighting
(IPW) to draw examples within each arm. This lets practitioners reuse an existing outcome model without
retraining it. For a least-squares learner, we show that balancing the
covariates across arms can remove bias even when the learner misestimates baseline risk.
We first isolate the effect of reweighting by holding the frozen model and
the number of examples per arm fixed. In simulations with strong confounding, IPW can restore the direction of
the effect when baseline risk depends on an interaction between observed features.
At 4,096 context rows, IPW reduces mean absolute effect error for both TabICL
and TabPFN v2 on LaLonde CPS and Microsoft, with mixed results on Hillstrom.
We then compare complete estimators on the three public benchmarks.
On each, ITFM with TabICL and equal allocation has lower mean absolute
error against the experimental reference than full-sample H{\'a}jek IPW,
the difference in mean outcomes on the same context rows, augmented IPW
and a causal forest.
\end{abstract}

\section{Introduction}
\label{sec:intro}

Suppose a school offers tutoring to students whose grades have fallen. A model
predicting end-of-year grades can use tutoring as a clue that a student was already
struggling. If it misses part of the student's academic history, it may predict grades
accurately and still make tutoring look harmful. For a school deciding whether to
expand the program, even the direction of the estimated effect matters.

Tabular foundation models such as TabPFN \citep{hollmann2025tabpfn} and TabICL
\citep{qu2025tabicl} read labeled rows from a
new table as context and predict outcomes without retraining. An S-learner includes
treatment as a feature, predicts each student's outcome twice, with and without
tutoring, and averages the differences. Its answer can depend on which students
the model sees as examples.

We introduce \textbf{ITFM} (Inverse Propensity Weighting for Tabular
Foundation Models). ITFM applies IPW to the selection of context examples
for a frozen S-learner. In the tutoring example, ITFM estimates each student's
probability of receiving tutoring from pretreatment records and uses it to
sample examples within each group. The school can reuse its existing grade
prediction model without retraining it.

The school can use all available pretreatment records to estimate how tutoring
was assigned, even when the model reads only a subset of students at prediction
time. We study this distinction by fixing the context at 4,096 rows and varying
which examples fill it. Assigning half the slots to each arm gives equal counts,
but the two groups may still have very different academic histories.

ITFM gives more weight among the controls to students who were likely to receive
tutoring but went without it. With exact propensities and adequate
overlap, the ideal draw gives both arms the same covariate distribution while
preserving the outcome distribution conditional on covariates and treatment
(Lemma~\ref{lem:pw}). This use of weighting follows the target trial
framework \citep{hernan2016trialemul}. We can vary the number of examples per arm
independently of the weighting rule.

A learner that recovers the conditional distribution exactly would give the same answer under either draw. For an
approximate learner, treatment can stand in for aspects of baseline risk that the
learner fails to fit, a form of regularization-induced confounding \citep{hahn2020bcf}.
We derive a bias identity for a least-squares S-learner that makes this dependence
explicit. This analysis motivates two empirical comparisons.

\paragraph{Reweighting can improve a frozen model.}
We first hold the model and the number of examples per arm fixed.
In simulations, we vary how strongly baseline risk predicts treatment and
how easily the learner can infer that risk. Under strong opposing selection,
both TabICL and TabPFN v2 estimate effects closer to the truth with IPW
when risk depends on an interaction. We then isolate the same change in
sampling probabilities on public data. Both models improve on LaLonde CPS
and Microsoft. On Hillstrom, mean error falls for TabICL and rises for TabPFN v2.

\paragraph{The contribution of outcome prediction.}
Reweighting can help a frozen model even when simply averaging outcomes
in each weighted arm would work equally well. To measure what prediction
adds, we compare TabICL with the difference in arm means on exactly the
same sampled rows. We also compare complete estimators, allowing
H{\'a}jek IPW to use the full sample. Across the three public studies,
ITFM with TabICL and equal allocation has lower mean absolute
error than the matched contrast and all seven benchmark baselines.

\section{Related work}
\label{sec:related}

\paragraph{Effects from tabular foundation models.} Prior-data fitted networks approximate
posterior predictions from a labeled context \citep{muller2022pfn}. TabPFN-2.5 uses a T-learner,
with one context per arm, on RealCause \citep{grinsztajn2025tabpfn25,neal2020realcause}. CausalPFN,
Do-PFN and CausalFM pretrain on causal tasks
\citep{balazadeh2025causalpfn,robertson2025dopfn,ma2025causalfm}. CFR balances arms in a learned
representation, while WeightedPFN fine-tunes TabPFN-3.5 to accept per-row weights
\citep{shalit2017estimating,xia2026weightedpfn}. We change only the context of an existing model.

\paragraph{Choosing the context.} Prior work retrieves examples for prediction in language and
tabular models \citep{liu2022kate,rubin2022epr,thomas2024localpfn,ma2025tabdpt}. We instead use
sampling importance resampling \citep{rubin1987sir} to target covariate balance. This applies the
inverse-propensity pseudo-population idea \citep{rosenbaum1983central,robins2000msm} and the
density-ratio view of covariate shift \citep{shimodaira2000improving} to a frozen model's context.
Our least-squares analysis relates to regression adjustment under random assignment
\citep{freedman2008regression,lin2013agnostic}.

\begin{figure*}[t]
  \centering
  \includegraphics[width=\textwidth]{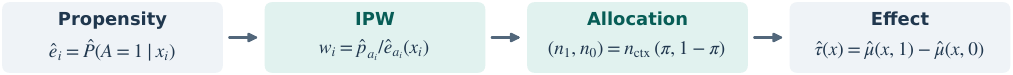}
  \caption{Context sampling for the ATE. Within each arm, draw in proportion to the clipped weights.
  Both predictions use the same $n_{\mathrm{ctx}}$ rows.}
  \label{fig:method}
\end{figure*}

\section{ITFM and causal context construction}
\label{sec:method}

\subsection{Building a causal context}
\label{sec:build}

We observe
\[
\mathcal{D}=\{(x_i,a_i,y_i)\}_{i=1}^n
\]
with covariates $x$, binary treatment $a\in\{0,1\}$ and outcome $y$. Write the propensity and the
probability of the received arm as
\[
\begin{aligned}
e(x)&=P(A=1\mid X=x),\\
e_a(x)&=P(A=a\mid X=x).
\end{aligned}
\]
ITFM reweights examples within each arm to approximate a context in which treatment is independent of the
covariates. It sets the treated share separately (Figure~\ref{fig:method}).

\begin{enumerate}
  \item \textbf{Propensity.} Fit $\hat e(x)$ by five-fold cross-fitting on the estimation sample
      using histogram gradient boosting.
  \item \textbf{Weights.} Let $\hat p_a$ be the marginal share of arm $a$ in the sampling
        pool. For an average treatment effect, use stabilized inverse-propensity weights
        \begin{equation}
        \label{eq:w-ate}
        w_i=\frac{\hat p_{a_i}}{\hat e_{a_i}(x_i)}.
        \end{equation}
        For an effect on the treated, as in LaLonde CPS, treated rows
        get weight $\hat p_1$ and control rows get weight
        \begin{equation}
        \label{eq:w-att}
        w_i=\hat p_1\,\frac{\hat e(x_i)}{1-\hat e(x_i)}.
        \end{equation}
        Clip each arm at its $0.99$ quantile.
  \item \textbf{Context draw.} Use five query folds. For each fold, compute the clipped
      weights on the other four folds. Draw one context of
      $n_{\mathrm{ctx}}=\min(4096,\text{pool size})$ rows with replacement, proportional to $w$
      within each arm, with treated share $\pi$ ($0.5$ in the main benchmarks).
  \item \textbf{Effect.} Using this context, the frozen model predicts each row in the held-out fold
        under both treatments,
        \begin{equation}
        \label{eq:tau-x}
        \hat\tau(x)=\hat\mu(x,1)-\hat\mu(x,0).
        \end{equation}
        The reported estimate is the mean over the rows $J$ that define the benchmark estimand,
        \begin{equation}
        \label{eq:estimate}
        \hat\theta=\frac{1}{|J|}\sum_{j\in J}\hat\tau(x_j),
        \end{equation}
        where $J$ contains every row for an ATE and the treated rows for an ATT or a sample ATT.
\end{enumerate}

Lemma~\ref{lem:pw} states the ideal draw, before clipping.

\begin{lemma}[Emulated trial, ideal draw]
\label{lem:pw}
Assume positivity, consistency and exact propensities. Without clipping, a uniformly chosen slot in the population construction has law
\begin{equation}
\label{eq:pw}
P_w(x,a,y)=R_X(x)\,\pi_a\,p(y\mid x,a),
\end{equation}
with
\[
\pi_1=\pi,\qquad \pi_0=1-\pi ,
\]
where $R_X(x)=p(x)$ under the ATE weights~\eqref{eq:w-ate} and $R_X(x)=p(x\mid A=1)$ under the ATT
weights~\eqref{eq:w-att}. Hence $A\perp X$ under $P_w$, both arms share the target covariate law
$R_X$, and under unconfoundedness
\[
p(y\mid x,a)=p(Y(a)\mid x).
\]
\end{lemma}

The proof is in Appendix~\ref{app:proof-pw}. The outcome conditional $p(y\mid x,a)$ is unchanged on
the support of the draw, and only the joint distribution of covariates and treatment is altered.
The common covariate law $R_X$ is a property of the ideal draw. Estimated or clipped weights can leave the covariate laws of the two arms different.

\subsection{Why the context matters for an imperfect learner}
\label{sec:theory}

\begin{figure}[t]
\centering
\includegraphics[width=.98\columnwidth]{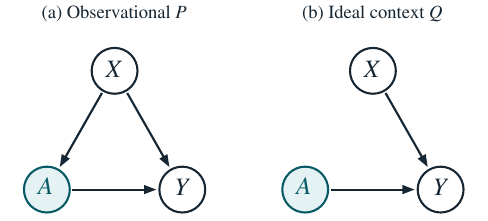}
\caption{Confounding and the distribution of examples. In the observational population,
pretreatment variables $X$ affect both treatment $A$ and outcome $Y$. In the ideal
weighted context, both arms have the same distribution of $X$. The right graph describes
the resampled law. The process that generated the original observations is unchanged.}
\label{fig:dag}
\end{figure}

\paragraph{What balance can change.}
Figure~\ref{fig:dag} separates a causal effect along $A\to Y$ from association along
$A\leftarrow X\to Y$. Consider a hypothetical treatment. Half the patients have severe
illness and half have mild illness. Without treatment, 10\% of severe cases and 50\% of
mild cases recover. Treatment raises the chance of recovery by 10 percentage points
(pp) in both groups. But 80\% of patients with severe illness receive treatment,
compared with 20\% of those with mild illness. The treated group starts 24 points
behind in expected recovery without treatment. Consequently, 28\% of treated patients
recover versus 42\% of untreated patients, a difference of $-14$ points.
With ideal ATE weights, half of each arm has severe illness. The weighted recovery
rates are 40\% with treatment and 30\% without.

The arithmetic establishes a reversal for the \emph{raw contrast}. A learner that uses
illness severity correctly already recovers the effect in the original population.
Section~\ref{sec:dagtest} varies how easily a learner can recover the same risk indicator
from observed features.

An S-learner contrasts predictions from one model on $(X,A)$. A T-learner fits one model per arm
\citep{kunzel2019metalearners}. If either recovered $p(y\mid x,a)$ perfectly, changing the context
would not change its predictions. We use restricted least-squares projections to study how
approximation error can affect the contrast. The calculation describes the projection. Its predictions for frozen models require empirical tests.

Let
\begin{equation}
\label{eq:mu}
\mu_a(x)=\mathbb{E}[Y\mid X=x,A=a],
\end{equation}
\begin{equation}
\label{eq:theta}
\theta_R=\mathbb{E}_{R_X}\!\left[\mu_1(X)-\mu_0(X)\right],
\end{equation}
where $R_X$ is the covariate distribution defining the estimand. For the average treatment effect
(ATE), $R_X$ is the population covariate distribution. For the average treatment effect on the
treated (ATT), it is the treated covariate distribution. Let $\mathcal{F}$ be a closed linear
class of functions of $x$ containing constants. Under the ideal causal context,
\begin{equation}
\label{eq:ideal}
\begin{aligned}
Q(X\mid A=0)&=Q(X\mid A=1)=R_X,\\
Q(A=1)&=\pi,\qquad 0<\pi<1.
\end{aligned}
\end{equation}
The same draw can be used jointly by an S-learner or separated into two arm-specific contexts for
a T-learner.

\begin{assumption}
\label{ass:main}
Consistency, unconfoundedness and overlap hold on the support of $R_X$, and the outcome surfaces and density
ratios used below are square-integrable.
\end{assumption}

\begin{proposition}[Bias of an approximate S-learner]
\label{prop:bias}
Suppose the outcome in the context is a baseline plus a constant effect,
\[
\mathbb{E}_Q[Y\mid X,A]=f(X)+\tau A,
\]
with $\mathbb{E}_Q[Y^2]<\infty$. Let $\hat\tau$ be the coefficient on $A$ in
the population least-squares fit of $g(X)+tA$ with $g\in\mathcal{F}$.
Write $\Pi$ for orthogonal projection onto $\mathcal{F}$ in $L^2(Q)$. The
propensity in the context is
\[
m_Q(x)=Q(A=1\mid X=x).
\]
The part of treatment the class cannot explain is
\[
\tilde A=A-\Pi A=A-\Pi m_Q.
\]
The part of the baseline the learner misses is
\[
r=f-\Pi f.
\]
If $\mathbb{E}_Q[\tilde A^2]>0$, the error of the estimated effect is
\begin{equation}
\label{eq:s-identity}
\hat\tau-\tau
=
\frac{\mathbb{E}_Q[\tilde A\,r(X)]}
     {\mathbb{E}_Q[\tilde A^2]},
\end{equation}
and it is bounded by
\begin{equation}
\label{eq:s-bound}
|\hat\tau-\tau|
\le
\frac{
\overbrace{\|m_Q-\Pi m_Q\|_Q}^{\substack{\text{propensity not}\\ \text{captured by } \mathcal{F}}}
\;
\overbrace{\|f-\Pi f\|_Q}^{\substack{\text{baseline}\\ \text{misfit}}}
}{\mathbb{E}_Q[\tilde A^2]}.
\end{equation}
Under the ideal causal context, $m_Q\equiv\pi$, so the first factor is zero, the bias is zero, and
\[
\mathbb{E}_Q[\tilde A^2]=\pi(1-\pi).
\]
\end{proposition}

The proof is in Appendix~\ref{app:proof-bias}. The bias vanishes if the class captures either the
baseline or the context propensity. The ideal weights make $m_Q$ constant, whereas a 50/50 draw
without reweighting leaves covariate differences between the arms. A frozen model need not use
$\hat e(x)$ as a feature in the same way as the least-squares learner.

\paragraph{Sign reversal.}
For $\tau>0$, the projection estimates a negative effect exactly when
\[
\mathbb E_Q[\tilde A\,r(X)]<-\tau\,\mathbb E_Q[\tilde A^2].
\]
For a negative effect the inequality reverses. A large baseline error alone is insufficient.
Its association with residual treatment must oppose the effect and exceed this threshold.
In the patient example the class of constants gives a bias of $-0.24$, while a class containing
the severity indicator gives zero bias. These are population statements. Variation across
finite contexts can also put a small effect on the wrong side of zero.

For heterogeneous effects, the ideal projection coefficient recovers the target average
(Appendix~\ref{app:proof-bias}). A separate projection in each arm has a related bias bound
(Proposition~\ref{prop:t-bias} in the appendix). Neither result establishes pointwise recovery.

\begin{remark}[Why a 50/50 split]
\label{rem:pi}
Under the ideal context law, consider a fixed-dimensional least-squares
S-learner fitted to $n_{\mathrm{ctx}}$ independent rows. For a nonsingular
design and constant conditional second moment $\sigma^2$ of the projection
residual, the empirical coefficient $\hat\tau_n$ for $n=n_{\mathrm{ctx}}$ satisfies
\begin{equation}
\label{eq:var}
\mathrm{Var}(\hat\tau_n)
\approx
\frac{\sigma^2}{n_{\mathrm{ctx}}\,\pi(1-\pi)},
\end{equation}
which is minimized at $\pi=0.5$. At fixed allocation, the variance decreases in inverse
proportion to the number of independent context rows. Resampling can repeat observations, so the number of slots need not equal
the number of independent observations. Appendix~\ref{app:proof-pi} derives the allocation result for both learners.
\end{remark}

\begin{table*}[!t]
\centering
\caption{\textbf{Reduction in mean absolute treatment effect error, in outcome units.}
Each entry is the unweighted MAE minus the MAE with IPW and overlap filtering,
averaged over 20 seeds. Positive values mean lower error after adjustment.
Both TabICL contexts use 2,048 rows per arm. Under confounding, treatment is more
likely for people whose expected outcomes without treatment are higher or lower,
as indicated below. At $\gamma=0$, assignment is random in both columns.}
\label{tab:synthetic}
\small
\begin{tabular*}{\textwidth}{@{\extracolsep{\fill}}lrrrr@{}}
\toprule
& \multicolumn{2}{c}{15,000 available rows} & \multicolumn{2}{c}{100,000 available rows}\\
\cmidrule(lr){2-3}\cmidrule(lr){4-5}
Confounding & Treated start higher & Treated start lower & Treated start higher & Treated start lower\\
\midrule
None ($\gamma=0$)     & $+0.027$ & $+0.012$ & $+0.016$ & $-0.013$\\
Moderate ($\gamma=1$) & $+0.286$ & $+0.115$ & $+0.074$ & $+0.074$\\
Strong ($\gamma=2$)   & $+0.143$ & $+0.277$ & $+0.277$ & $+0.347$\\
\bottomrule
\end{tabular*}
\end{table*}

\begin{remark}[Treated share and shrinkage]
\label{rem:shrink}
A regularized learner pulls weakly identified contrasts toward zero. To see the role of $\pi$, keep
the setting of Proposition~\ref{prop:bias} under the ideal causal context and add a ridge penalty
$(\lambda/n_{\mathrm{ctx}})\,t^2$ on the treatment coefficient only. The penalized population coefficient is
\begin{equation}
\label{eq:shrink}
\hat\tau
=
\tau\,
\frac{n_{\mathrm{ctx}}\,\pi(1-\pi)}{n_{\mathrm{ctx}}\,\pi(1-\pi)+\lambda}.
\end{equation}
In this ideal setting the bias points toward zero, is smallest in magnitude at $\pi=0.5$, and
shrinks as the context grows. This separates attenuation from confounding. When the contrast
still reflects residual confounding, weakening its pull toward zero can make the estimate farther
from the causal effect. The ridge calculation illustrates one possible source of attenuation in a frozen learner. The derivation is in
Appendix~\ref{app:proof-shrink}.
\end{remark}

\subsection{Covariate balance and effective sample size}
\label{sec:when}

Weighting can reduce bias when the arms differ on covariates that the
learner handles poorly. It can also concentrate the draw on a few examples.
We measure balance by the mean absolute standardized mean difference (SMD)
across observed features \citep{austin2015iptw}. We measure repetition by
counting distinct rows and computing the effective sample size (ESS) of
each arm from the number of times each row appears \citep{kish1965}.

\section{Reweighting under controlled confounding}
\label{sec:synthetic}

For a practitioner already using a frozen S-learner, the decision is which
examples to supply at inference time. Each comparison holds the model,
query rows and arm counts fixed. The first simulation varies selection
strength and tests weighting together with filtering. The patient simulation
isolates weighting and varies how the model observes illness severity.
Comparing predictions with weighted outcome means changes
the estimator itself. We study that choice on the public benchmarks in
Section~\ref{sec:results}.

\subsection{Varying the strength of confounding}

We hold the context at 4,096 rows and vary how strongly baseline risk predicts treatment
while keeping the expected treatment rate at 5\% and the true effect at $0.35$.
For a nonlinear score $s(X)$, assignment follows
\[
  P(A=1\mid X)=\operatorname{logit}^{-1}(\alpha+\gamma s(X)).
\]
We calibrate $\alpha$ to maintain the treatment rate. At $\gamma=0$ treatment
is random. As $\gamma$ increases, units with high scores are more likely to
receive treatment. Setting the baseline outcome to $+4s(X)$ or $-4s(X)$ makes
these units more or less likely to do well without treatment.

We estimate propensities by cross-fitting across each pool of 15,000 or
100,000 rows. In each query fold, TabICL reads 2,048 examples per arm drawn
from the other folds. Thus the larger pool supplies more candidates for selection
at the same context budget. One draw
samples uniformly within each arm. The other applies the overlap filter and
samples with inverse propensity weights. Table~\ref{tab:synthetic} measures
the joint contribution of these two changes at fixed allocation. For each seed
we compute $|\hat{\theta}-0.35|$ for each method. The bottom-right entry,
$+0.347$, means that when treatment strongly favors people with poorer expected
outcomes, weighting and filtering reduce this error by $0.347$ outcome units
on average. The true treatment effect remains $+0.35$ throughout.

Under random assignment, the difference in mean absolute error is at most
$0.027$ in magnitude. Under confounding, the weighted, filtered draw reduces
error in all eight comparisons. In the larger pool the reduction grows from
$0.074$ in both directions at moderate confounding to $0.277$ and $0.347$
at strong confounding. In the smaller pool, the gain depends on direction.

Equal allocation itself can be costly. Sampling from a single weighted pool
without fixed arm counts gives the lowest error of the four methods in all
eight confounded settings. Even its smallest mean error, $0.770$, exceeds
the true effect of $0.35$. Appendix~\ref{app:rare} gives the simulation details. Section~\ref{sec:bench} isolates IPW on public data
by using the same eligibility rule in both arms of each comparison.

\subsection{Sign recovery under observed confounding}
\label{sec:dagtest}

\begin{figure}[t]
\centering
\includegraphics[width=.95\columnwidth]{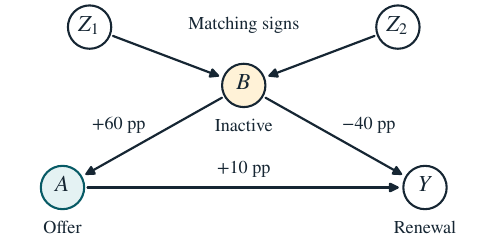}
\caption{Simulated treatment at $d=0.30$ and $\tau=0.10$. Matching signs of
$Z_1$ and $Z_2$ indicate severe illness ($B=1$). Compared with mild cases,
severe cases are 60 percentage points more likely to receive treatment and
40 points less likely to recover at either treatment status. Treatment raises
recovery by 10 points in both groups.}
\label{fig:offer}
\end{figure}

Figure~\ref{fig:offer} instantiates the graph in Figure~\ref{fig:dag}. Half the
patients have severe illness in expectation. We draw treatment $A$ and recovery $Y$ with
probabilities
\[
\begin{aligned}
P(A=1\mid B)&=0.5+d(2B-1),\\
P(Y=1\mid B,A)&=0.5-0.4B+\tau A.
\end{aligned}
\]
The fractions of severe cases in the two arms differ by $2d$, so the raw recovery
contrast is $\tau-0.8d$. In the figure's example it is $-14$ pp despite a
positive effect. We measure $-13.96$ pp over 20 simulated samples.

We give both models the same assignments and outcomes. In one representation,
illness severity is an explicit feature. In the other, the model must infer it from
two observed Gaussian features. Each feature alone is independent of illness severity.
We compare uniform sampling within arms, fitted IPW and IPW using the true
propensities, all at equal allocation without filtering.

\begin{table}[t]
\centering
\caption{Mean estimated effect of treatment on recovery, in percentage points.
Each row averages 20 seeds with 4,096 context rows split equally between arms.
The models infer illness severity from two observed features.}
\label{tab:offersigns}
\small
\setlength{\tabcolsep}{2pt}
\begin{tabular*}{\columnwidth}{@{\extracolsep{\fill}}lrrr@{}}
\toprule
Model & True effect & Without IPW & With IPW\\
\midrule
TabICL & $+10$ & $-2.53$ & $+5.33$\\
       & $-10$ & $+3.01$ & $-4.18$\\
\midrule
TabPFN v2 & $+10$ & $+0.38$ & $+6.80$\\
          & $-10$ & $+0.93$ & $-5.02$\\
\bottomrule
\end{tabular*}
\end{table}

We pair $(d,\tau)=(0.30,0.10)$ with $(-0.30,-0.10)$ so the raw contrast
opposes the true effect in both cases. In the first scenario, sicker patients
receive treatment more often and treatment raises recovery by 10 pp.
TabICL estimates a decrease of 2.53 pp on average without IPW and an increase
of 5.33 pp with fitted IPW (Table~\ref{tab:offersigns}). TabPFN v2 already
estimates a small increase without IPW. In the second scenario, patients with
mild illness receive treatment more often and treatment lowers recovery by
10 pp. Both models estimate an increase without IPW and a decrease with IPW.
Weighting brings all four means closer to the true effects, though each still
understates the magnitude. With fitted IPW, each model recovers the
correct direction on all 20 seeds for each effect
(Table~\ref{tab:offer-frequency} in Appendix~\ref{app:dag}).

In the interaction setting, IPW reduces the mean absolute difference in the shares of severe cases between
context arms from 60.2 to 11.9 pp. Oracle IPW reduces this gap to 1.4 pp and
further improves accuracy. Appendix~\ref{app:dag} reports all selection
strengths, directions and the smaller context experiment.

\begin{table*}[t]
\centering
\caption{Accuracy at 4,096 rows. Mean absolute effect error $\pm$ SD over 20 paired
runs of each frozen S-learner with equal allocation and no additional filtering.
Reductions use unrounded means. Wins count pairs with lower error under IPW.
CPS uses dollars, Microsoft performance units and pooled Hillstrom percentage points.}
\label{tab:ipw}
\small
\setlength{\tabcolsep}{5pt}
\begin{tabular*}{\textwidth}{@{\extracolsep{\fill}}llrrrrr@{}}
\toprule
Model & Study & Without IPW & With IPW & Reduction & Wins & Raw $p$\\
\midrule
TabICL & CPS & \pmsd{660}{256} & \textbf{\pmsd{128}{100}} & 80.7\% & 19 & $<.001$\\
 & Microsoft DR & \pmsd{0.121}{0.084} & \textbf{\pmsd{0.087}{0.051}} & 28.3\% & 14 & .058\\
 & Hillstrom & \pmsd{0.98}{0.79} & \textbf{\pmsd{0.87}{0.82}} & 10.8\% & 10 & .546\\
\midrule
TabPFN v2 & CPS & \pmsd{2,222}{312} & \textbf{\pmsd{333}{173}} & 85.0\% & 20 & $<.001$\\
 & Microsoft DR & \pmsd{0.342}{0.143} & \textbf{\pmsd{0.190}{0.109}} & 44.3\% & 16 & $<.001$\\
 & Hillstrom & \textbf{\pmsd{1.20}{0.86}} & \pmsd{1.37}{1.01} & $-14.4$\% & 8 & .312\\
\bottomrule
\end{tabular*}
\end{table*}

\section{Effect of IPW across frozen models}
\label{sec:bench}

We give TabICL and TabPFN v2 2,048 slots per arm in each query fold.
Within each model we change only the sampling probabilities. Both variants
use the same queries, folds and eligible rows, sample with replacement and
apply no additional overlap filter. This comparison isolates IPW at fixed allocation.

\paragraph{Confounding in the public benchmarks.}
We focus on three settings in which treated and control groups can differ
substantially in their expected outcomes without treatment. Each has an
experimental reference. In CPS and Microsoft, the strength of confounding
is unknown. In Hillstrom, we control the strength of selection directly.

\emph{LaLonde CPS} pairs 185 job-training participants with controls from the Current
Population Survey \citep{lalonde1986,dehejia1999}. We target the effect on participants,
in dollars of earnings. The external controls can have different earnings
prospects from the participants even without training. Weighting shifts the
control sample toward the participants' covariate distribution.

\emph{Microsoft} pairs voluntary adoption of a software update with a
randomized rollout. Only 4.5\% of the observational cohort opted in.
We score all methods against the published \emph{full-sample} experimental
ATE of $0.205$ (SE $0.059$), the doubly robust (DR) estimate in
\citet[Table~F.1]{young2026msft}. We use the common outcome cutoff from
the replication code \citep{microsoft2026replication}. It leaves the
experimental sample intact (Appendix~\ref{app:bench}).

\emph{Hillstrom} compares the effect of either email campaign on visits with no email
\citep{hillstrom2008}. We use the OSRCT procedure
\citep{gentzel2021osrct} to induce strong selection ($\beta=3$) and report effects in percentage points.
Since two of the three trial arms receive email, selection can change the
mix of customers. We weight the randomized trial to match the expected
customer mix after selection. Appendix~\ref{app:bench} also reports results
against the original trial contrast.

\begin{table}[t]
\centering
\caption{Mean TabPFN v2 effect estimates over 20 paired seeds with 4,096
context rows and equal allocation. CPS reports earnings in dollars.
Microsoft uses the doubly robust experimental reference.}
\label{tab:sign}
\small
\setlength{\tabcolsep}{2pt}
\begin{tabular*}{\columnwidth}{@{\extracolsep{\fill}}lrrr@{}}
\toprule
Study & Reference & Without IPW & With IPW\\
\midrule
CPS (\$) & $+1{,}794$ & $-428$ & $+1{,}485$\\
Microsoft DR & $+0.205$ & $-0.122$ & $+0.056$\\
\bottomrule
\end{tabular*}
\end{table}

\paragraph{Paired comparisons.}
Each seed gives a single estimate averaged over the relevant queries. We measure absolute
error against a fixed experimental estimate. We pair methods by seed and report raw
two-sided Wilcoxon signed-rank $p$-values on the differences in absolute errors
\citep{wilcoxon1945individual}. We use 20 seeds per main comparison. They vary the
folds and contexts on CPS, the 15,000-device sample on Microsoft and the selection
and sampling on Hillstrom. The resulting variation is conditional on the study and
reference. The folds and individual predictions contribute to one estimate per seed.
Appendix~\ref{app:bench} examines sensitivity to the Microsoft and Hillstrom references.

\paragraph{Accuracy.}
Table~\ref{tab:ipw} shows that both models benefit most on CPS. With only 185
treated participants, increasing the number of treated slots cannot supply new
participants. The ATT weights are constant for those rows. Weighting changes the sampling probabilities only for controls. For TabPFN v2 the weighted
estimate is closer to the trial reference on every seed. For TabICL it is closer on 19.

On Microsoft, weighting moves the two models in opposite directions. TabICL starts
above the reference and TabPFN v2 below it. Mean error falls for both, though the
TabICL difference is less precise. On Hillstrom, TabPFN v2 has almost the same mean
estimate with and without weighting. Its standard deviation across seeds increases
from 1.48 to 1.71 pp and its mean absolute error increases. TabICL improves on 10
of 20 pairs. These results give little evidence for a consistent gain on this task.

\begin{table}[t]
\centering
\caption{Covariate imbalance in the contexts from Table~\ref{tab:ipw}.
Each arm has 2,048 slots. Lower mean absolute SMD indicates better balance.
Reductions use unrounded values.}
\label{tab:context-balance}
\small
\setlength{\tabcolsep}{2pt}
\begin{tabular*}{\columnwidth}{@{\extracolsep{\fill}}lrrr@{}}
\toprule
Study & Without IPW & With IPW & Reduction\\
\midrule
CPS & 1.178 & 0.287 & 76\%\\
Microsoft & 0.104 & 0.057 & 45\%\\
Hillstrom & 0.324 & 0.076 & 76\%\\
\bottomrule
\end{tabular*}
\end{table}

\paragraph{Balance and repetition.}
IPW reduces measured imbalance on all three studies
(Table~\ref{tab:context-balance}). On Hillstrom the reduction is as large
as on CPS in relative terms, yet the models show mixed gains. The same
2,048 control slots on Hillstrom represent an effective sample of 1,354
rows without IPW and 390 with IPW (Appendix~\ref{app:context-diversity}).
Better balance alone does not guarantee lower effect error.

\begin{table*}[t]
\centering
\caption{Mean absolute effect error $\pm$ SD across 20 runs. Each $p$ compares the
row with ITFM (TabICL) using paired absolute errors. Bold marks the lowest
displayed mean.}
\label{tab:main}
\small
\setlength{\tabcolsep}{3pt}
\begin{tabular*}{\textwidth}{@{\extracolsep{\fill}}lrrrrrr@{}}
\toprule
&\multicolumn{2}{c}{LaLonde CPS (\$)}&\multicolumn{2}{c}{Microsoft DR}&\multicolumn{2}{c}{Hillstrom (pp)}\\
\cmidrule(lr){2-3}\cmidrule(lr){4-5}\cmidrule(lr){6-7}
Estimator & Error & $p$ & Error & $p$ & Error & $p$\\
\midrule
Uniform TabICL & \pmsd{956}{308}&$<.001$&\pmsd{.158}{.108}&.024&\pmsd{1.13}{.86}&.114\\
TabICL, equal allocation & \pmsd{660}{256}&$<.001$&\pmsd{.121}{.084}&.014&\pmsd{.98}{.79}&.277\\
H{\'a}jek IPW &\pmsd{242}{160}&.105&\pmsd{.182}{.147}&.0037&\pmsd{1.63}{1.38}&.011\\
AIPW &\pmsd{411}{106}&$<.001$&\pmsd{.121}{.067}&.064&\pmsd{1.60}{1.13}&.0017\\
AIPW (TabICL) &\pmsd{277}{172}&.019&\pmsd{.183}{.103}&.002&\pmsd{1.55}{1.30}&.015\\
CausalPFN &\pmsd{384}{0}&$<.001$&\pmsd{.216}{.089}&$<.001$&\pmsd{1.08}{.74}&.097\\
Causal forest &\pmsd{202}{155}&.368&\pmsd{.259}{.125}&$<.001$&\pmsd{1.05}{.83}&.097\\
\midrule
\textbf{ITFM (TabICL)} &\textbf{\pmsd{151}{114}}&---&\textbf{\pmsd{.084}{.055}}&---&\textbf{\pmsd{.75}{.53}}&---\\
\bottomrule
\end{tabular*}
\end{table*}

\paragraph{Direction of the estimated effect.}
With IPW, the mean TabPFN v2 estimate changes from negative to positive
on both CPS and Microsoft (Table~\ref{tab:sign}). On CPS, the estimated
earnings gain of \$1,485 approaches the experimental estimate of \$1,794.
On Microsoft, the weighted mean of $+0.056$ remains well below the
reference of $+0.205$. The unweighted TabICL means already have the
experimental direction on all three studies (Table~\ref{tab:allsigns}).

\section{Comparison with causal estimators}
\label{sec:results}

Section~\ref{sec:bench} compares two ways to draw examples for the same
model. Here we compare estimators by their absolute error against the same
experimental reference. For ITFM with TabICL, we draw 2,048 examples per arm with
replacement using IPW. These runs also apply an optional overlap filter to the sampling
pool. The query rows and references are unchanged. Appendix~\ref{app:filter}
reports the rule and the results without it.

\begin{table*}[!t]
\centering
\caption{Allocation and replacement with TabICL and IPW. Entries give mean absolute
effect error $\pm$ SD over 20 runs at 4,096 rows. Each $p$ compares paired errors
against equal allocation with replacement. All rows use the same sampling pool.}
\label{tab:replacement}
\small
\setlength{\tabcolsep}{3pt}
\begin{tabular*}{\textwidth}{@{\extracolsep{\fill}}lrrrrrr@{}}
\toprule
 &\multicolumn{2}{c}{CPS (\$)}&\multicolumn{2}{c}{Microsoft DR}&\multicolumn{2}{c}{Hillstrom (pp)}\\
Draw & Error & $p$ & Error & $p$ & Error & $p$\\
\midrule
Pooled draw & \pmsd{164}{118} & .956 & \pmsd{.123}{.087} & .070 & \pmsd{1.00}{.82} & .070\\
Distinct rows & \pmsd{644}{69} & $<.001$ & \pmsd{.172}{.085} & .004 & \pmsd{.97}{.71} & .114\\
\midrule
\textbf{Equal split with replacement} & \pmsd{151}{114} & --- & \pmsd{.084}{.055} & --- & \pmsd{.75}{.53} & ---\\
\bottomrule
\end{tabular*}
\end{table*}

\paragraph{Where to use the propensity.}
The H{\'a}jek estimator applies normalized weights to outcomes from the full sample
\citep{hajek1971comment}. Augmented inverse propensity weighting (AIPW) combines
outcome predictions with a weighted residual correction \citep{robins1994ipw,cherno2018dml}.
We evaluate AIPW both with boosted trees and with uniform-context TabICL predictions.
The latter comparison asks whether the stage at which we use propensity information
matters for the same backbone. We also compare with CausalPFN
\citep{balazadeh2025causalpfn} and a causal forest \citep{wager2018causalforest}.
Appendix~\ref{app:baselines} gives implementation details.

\paragraph{Prediction on the same weighted rows.}
The full-sample H{\'a}jek comparison changes both the rows used and the
estimator. To isolate the prediction step, we hold the draw fixed and
subtract the mean control outcome from the mean treated outcome.
Replacing this difference with TabICL predictions reduces mean absolute
error from \$1,202 to \$151 on CPS, from .246 to .084 on Microsoft and
from .96 to .75 pp on Hillstrom. A second direct estimate averages over
all possible draws under the same sampling rule (matched H{\'a}jek).
For both comparisons, the paired differences are significant at the
5\% level on CPS and Microsoft and inconclusive on Hillstrom
(Table~\ref{tab:matched-direct}).

\paragraph{Results.}
ITFM with TabICL and equal allocation has lower mean error than each of the seven baselines in
Table~\ref{tab:main} on these selected settings. Relative to uniform TabICL the
reductions are 84\% on CPS, 47\% on Microsoft and 34\% on Hillstrom.
The precision varies considerably. On CPS the difference from a causal forest
is about \$51 ($p=.368$). On Hillstrom the difference from uniform TabICL
is 0.39 pp ($p=.114$). Against AIPW using TabICL, the reductions are 46\%, 54\%
and 52\%, respectively. This comparison favors changing the examples the model
reads in these settings. It also changes the allocation and overlap rule, so it
cannot attribute the entire difference to weighting.

\section{Ablations and limitations}
\label{sec:ablation}

\paragraph{Within-arm weighting.}
Table~\ref{tab:ipw} isolates IPW by keeping the number of examples in each arm
fixed. The largest relative gain for TabICL occurs on CPS, where mean absolute
error falls from \$660 to \$128.

\paragraph{Allocation.}
Table~\ref{tab:replacement} holds the weights, sampling pool and query folds
fixed. Drawing from a single weighted pool lets the treated share vary.
Compared with an equal split, mean error rises from \$151 to \$164 on CPS,
from $0.084$ to $0.123$ on Microsoft and from $0.75$ to $1.00$ pp on Hillstrom.
The paired comparisons leave substantial uncertainty about these differences.

\paragraph{Replacement.}
Requiring distinct examples raises error to \$644 on CPS and $0.172$ on Microsoft.
Neither study reliably supplies 2,048 distinct treated examples per fold.
When one arm runs short, we fill the remaining slots from the other arm.
This comparison therefore changes both repetition and the attainable arm counts.

\subsection{Limitations}
\label{sec:limits}
Our causal interpretation requires recorded confounders, overlap and a consistent
treatment definition. Estimated propensities and clipping can leave imbalance.
A trial contrast is itself an estimate, and participants in a trial and an
observational sample need not respond in the same way. Additional seeds on the
same study cannot resolve either issue.

\section{Discussion and conclusion}
\label{sec:conclusion}
Our experiments distinguish the benefit of weighting within a model from
the performance of the complete estimator. With 4,096 context rows, IPW
improves both frozen models when they must infer baseline risk from an
interaction under strong opposing selection. Both also improve on CPS and
Microsoft, while the effect of weighting on Hillstrom depends on the model.
In the comparison with causal estimators, ITFM with TabICL
has the lowest mean absolute error on each of the three studies. The paired
comparisons leave uncertainty about several of these differences.

In an existing prediction workflow, the same frozen model can serve both tasks.
Practitioners can keep their usual context for forecasting and build a separate
propensity-weighted context for estimating effects. Each use requires its own
validation since the sampling rule changes the distribution of examples.

The projection analysis links bias to imbalance in the part of baseline risk
the learner misses. A practical open question is how to estimate the relevant residual imbalance from
observational data well enough to choose the draw and the allocation before seeing
a trial reference.

\section*{Impact Statement}

ITFM lets practitioners reuse a frozen prediction model to estimate treatment
effects. When sicker patients receive treatment more often, for example, a
model may mistake their lower recovery rate for harm caused by treatment.
Reweighting can correct this error, but it can also amplify bias. Either
error could change who receives care.

Unmeasured confounding can persist after weighting. Filtering the context
can also exclude patients who remain in the target population. High-stakes
applications require independent evidence about treatment assignment and
validation in the intended population. Because reweighting changes the
distribution of examples, practitioners should validate forecasts separately
before using the same context for prediction.

\urlstyle{same}
\bibliography{bib}

@article{austin2015iptw,
  author  = {Austin, Peter C. and Stuart, Elizabeth A.},
  title   = {Moving towards best practice when using inverse probability of treatment weighting ({IPTW}) using the propensity score to estimate causal treatment effects in observational studies},
  journal = {Statistics in Medicine},
  year    = {2015},
  volume  = {34},
  number  = {28},
  pages   = {3661--3679},
  doi     = {10.1002/sim.6607}
}

@article{bach2022doubleml,
  author  = {Bach, Philipp and Chernozhukov, Victor and Kurz, Malte S. and Spindler, Martin},
  title   = {{DoubleML} -- An Object-Oriented Implementation of Double Machine Learning in {Python}},
  journal = {Journal of Machine Learning Research},
  volume  = {23},
  number  = {53},
  pages   = {1--6},
  year    = {2022},
  url = {https://www.jmlr.org/papers/v23/21-0862.html}
}

@inproceedings{balazadeh2025causalpfn,
  title     = {{CausalPFN}: Amortized Causal Effect Estimation via In-Context Learning},
  author    = {Balazadeh, Vahid and Kamkari, Hamidreza and Thomas, Valentin and Li, Benson and Ma, Junwei and Cresswell, Jesse C. and Krishnan, Rahul G.},
  booktitle = {Advances in Neural Information Processing Systems},
  year      = {2025},
  eprint    = {2506.07918},
  archiveprefix = {arXiv},
  url       = {https://arxiv.org/abs/2506.07918}
}

@misc{battocchi2019econml,
  author       = {Battocchi, Keith and Dillon, Eleanor and Hei, Maggie and Lewis, Greg and Oka, Paul and Oprescu, Miruna and Syrgkanis, Vasilis},
  title        = {{EconML}: A {Python} Package for {ML}-Based Heterogeneous Treatment Effects Estimation},
  howpublished = {\url{https://github.com/py-why/EconML}},
  year         = {2019}
}

@article{cherno2018dml,
  title   = {Double/Debiased Machine Learning for Treatment and Structural Parameters},
  author  = {Chernozhukov, Victor and Chetverikov, Denis and Demirer, Mert and Duflo, Esther and Hansen, Christian and Newey, Whitney and Robins, James M.},
  journal = {The Econometrics Journal},
  volume  = {21},
  number  = {1},
  pages   = {C1--C68},
  year    = {2018},
  doi     = {10.1111/ectj.12097}
}

@article{dehejia1999,
  title   = {Causal Effects in Nonexperimental Studies: Reevaluating the Evaluation of Training Programs},
  author  = {Dehejia, Rajeev H. and Wahba, Sadek},
  journal = {Journal of the American Statistical Association},
  volume  = {94},
  number  = {448},
  pages   = {1053--1062},
  year    = {1999},
  doi     = {10.1080/01621459.1999.10473858}
}

@article{freedman2008regression,
  title   = {On Regression Adjustments to Experimental Data},
  author  = {Freedman, David A.},
  journal = {Advances in Applied Mathematics},
  volume  = {40},
  number  = {2},
  pages   = {180--193},
  year    = {2008},
  doi     = {10.1016/j.aam.2006.12.003}
}

@inproceedings{gentzel2021osrct,
  title     = {How and Why to Use Experimental Data to Evaluate Methods for Observational Causal Inference},
  author    = {Gentzel, Amanda M. and Pruthi, Purva and Jensen, David},
  booktitle = {Proceedings of the 38th International Conference on Machine Learning},
  series    = {Proceedings of Machine Learning Research},
  volume    = {139},
  pages     = {3660--3671},
  year      = {2021},
  url       = {https://proceedings.mlr.press/v139/gentzel21a.html}
}

@article{grinsztajn2025tabpfn25,
  author  = {Grinsztajn, L{\'e}o and Fl{\"o}ge, Klemens and Key, Oscar and Birkel, Felix and Jund, Philipp and Roof, Brendan and J{\"a}ger, Benjamin and Safaric, Dominik and Alessi, Simone and Hayler, Adrian and Manium, Mihir and Yu, Rosen and Jablonski, Felix and Hoo, Shi Bin and Garg, Anurag and Robertson, Jake and B{\"u}hler, Magnus and Moroshan, Vladyslav and Purucker, Lennart and Cornu, Clara and Wehrhahn, Lilly Charlotte and Bonetto, Alessandro and Sch{\"o}lkopf, Bernhard and Gambhir, Sauraj and Hollmann, Noah and Hutter, Frank},
  title   = {{TabPFN}-2.5: Advancing the State of the Art in Tabular Foundation Models},
  journal = {arXiv preprint arXiv:2511.08667},
  year    = {2025},
  url     = {https://arxiv.org/abs/2511.08667}
}

@article{hahn2020bcf,
  title   = {Bayesian Regression Tree Models for Causal Inference: Regularization, Confounding, and Heterogeneous Effects},
  author  = {Hahn, P. Richard and Murray, Jared S. and Carvalho, Carlos M.},
  journal = {Bayesian Analysis},
  volume  = {15},
  number  = {3},
  pages   = {965--1056},
  year    = {2020},
  doi     = {10.1214/19-BA1195},
  eprint  = {1706.09523},
  archiveprefix = {arXiv}
}

@incollection{hajek1971comment,
  author    = {H{\'a}jek, Jaroslav},
  title     = {Comment on ``An Essay on the Logical Foundations of Survey Sampling, Part One'' by {D. Basu}},
  booktitle = {Foundations of Statistical Inference},
  editor    = {Godambe, V. P. and Sprott, D. A.},
  publisher = {Holt, Rinehart and Winston},
  address   = {Toronto},
  pages     = {236},
  year      = {1971}
}

@article{hernan2016trialemul,
  author  = {Hern{\'a}n, Miguel A. and Robins, James M.},
  title   = {Using Big Data to Emulate a Target Trial When a Randomized Trial Is Not Available},
  journal = {American Journal of Epidemiology},
  volume  = {183},
  number  = {8},
  pages   = {758--764},
  year    = {2016},
  doi = {10.1093/aje/kwv254}
}

@misc{hillstrom2008,
  author       = {Hillstrom, Kevin},
  title        = {The {MineThatData} E-Mail Analytics and Data Mining Challenge},
  howpublished = {MineThatData blog},
  year         = {2008},
  month        = mar,
  url          = {https://blog.minethatdata.com/2008/03/minethatdata-e-mail-analytics-and-data.html}
}

@article{hollmann2025tabpfn,
  title   = {Accurate Predictions on Small Data with a Tabular Foundation Model},
  author  = {Hollmann, Noah and M{\"u}ller, Samuel and Purucker, Lennart and Krishnakumar, Arjun and K{\"o}rfer, Max and Hoo, Shi Bin and Schirrmeister, Robin Tibor and Hutter, Frank},
  journal = {Nature},
  volume  = {637},
  number  = {8045},
  pages   = {319--326},
  year    = {2025},
  doi     = {10.1038/s41586-024-08328-6}
}

@book{kish1965,
  title     = {Survey Sampling},
  author    = {Kish, Leslie},
  publisher = {John Wiley \& Sons},
  address   = {New York},
  year      = {1965},
  isbn      = {978-0-471-48900-9}
}

@article{kunzel2019metalearners,
  author  = {K{\"u}nzel, S{\"o}ren R. and Sekhon, Jasjeet S. and Bickel, Peter J. and Yu, Bin},
  title   = {Metalearners for Estimating Heterogeneous Treatment Effects Using Machine Learning},
  journal = {Proceedings of the National Academy of Sciences},
  volume  = {116},
  number  = {10},
  pages   = {4156--4165},
  year    = {2019},
  doi = {10.1073/pnas.1804597116}
}

@article{lalonde1986,
  title   = {Evaluating the Econometric Evaluations of Training Programs with Experimental Data},
  author  = {LaLonde, Robert J.},
  journal = {American Economic Review},
  volume  = {76},
  number  = {4},
  pages   = {604--620},
  year    = {1986}
}

@article{lin2013agnostic,
  title   = {Agnostic Notes on Regression Adjustments to Experimental Data: Reexamining Freedman's Critique},
  author  = {Lin, Winston},
  journal = {The Annals of Applied Statistics},
  volume  = {7},
  number  = {1},
  pages   = {295--318},
  year    = {2013},
  doi     = {10.1214/12-AOAS583},
  eprint  = {1208.2301},
  archiveprefix = {arXiv}
}

@inproceedings{liu2022kate,
  title     = {What Makes Good In-Context Examples for {GPT}-3?},
  author    = {Liu, Jiachang and Shen, Dinghan and Zhang, Yizhe and Dolan, Bill and Carin, Lawrence and Chen, Weizhu},
  booktitle = {Proceedings of Deep Learning Inside Out ({DeeLIO} 2022): The 3rd Workshop on Knowledge Extraction and Integration for Deep Learning Architectures},
  pages     = {100--114},
  year      = {2022},
  url       = {https://aclanthology.org/2022.deelio-1.10/},
  doi       = {10.18653/v1/2022.deelio-1.10},
  eprint    = {2101.06804},
  archiveprefix = {arXiv}
}

@inproceedings{ma2025causalfm,
  title     = {Foundation Models for Causal Inference via Prior-Data Fitted Networks},
  author    = {Ma, Yuchen and Frauen, Dennis and Javurek, Emil and Feuerriegel, Stefan},
  booktitle = {International Conference on Learning Representations},
  year      = {2026},
  eprint    = {2506.10914},
  archiveprefix = {arXiv},
  url       = {https://arxiv.org/abs/2506.10914}
}

@inproceedings{ma2025tabdpt,
  title     = {{TabDPT}: Scaling Tabular Foundation Models on Real Data},
  author    = {Ma, Junwei and Thomas, Valentin and Hosseinzadeh, Rasa and Labach, Alex and Kamkari, Hamidreza and Cresswell, Jesse C. and Golestan, Keyvan and Yu, Guangwei and Caterini, Anthony L. and Volkovs, Maksims},
  booktitle = {Advances in Neural Information Processing Systems},
  year      = {2025},
  volume    = {38},
  eprint    = {2410.18164},
  archiveprefix = {arXiv},
  url       = {https://arxiv.org/abs/2410.18164}
}

@misc{microsoft2026replication,
  author = {{Microsoft}},
  title  = {Replication Data and Code for {Reevaluating Causal Estimation Methods with Data from a Product Release}},
  year   = {2026},
  url    = {https://github.com/microsoft/Reevaluating-Causal-Estimation-Methods}
}

@inproceedings{muller2022pfn,
  title     = {Transformers Can Do Bayesian Inference},
  author    = {M{\"u}ller, Samuel and Hollmann, Noah and Arango, Sebastian Pineda and Grabocka, Josif and Hutter, Frank},
  booktitle = {International Conference on Learning Representations},
  year      = {2022},
  eprint    = {2112.10510},
  archiveprefix = {arXiv},
  url       = {https://openreview.net/forum?id=KSugKcbNf9}
}

@article{neal2020realcause,
  author  = {Neal, Brady and Huang, Chin-Wei and Raghupathi, Sunand},
  title   = {{RealCause}: Realistic Causal Inference Benchmarking},
  journal = {arXiv preprint arXiv:2011.15007},
  year    = {2020},
  url     = {https://arxiv.org/abs/2011.15007}
}

@inproceedings{qu2025tabicl,
  title     = {{TabICL}: A Tabular Foundation Model for In-Context Learning on Large Data},
  author    = {Qu, Jingang and Holzm{\"u}ller, David and Varoquaux, Ga{\"e}l and {Le Morvan}, Marine},
  booktitle = {Proceedings of the 42nd International Conference on Machine Learning},
  series    = {Proceedings of Machine Learning Research},
  volume    = {267},
  pages     = {50817--50847},
  year      = {2025},
  eprint    = {2502.05564},
  archiveprefix = {arXiv},
  url       = {https://proceedings.mlr.press/v267/qu25d.html}
}

@inproceedings{robertson2025dopfn,
  title     = {{Do-PFN}: In-Context Learning for Causal Effect Estimation},
  author    = {Robertson, Jake and Reuter, Arik and Guo, Siyuan and Hollmann, Noah and Hutter, Frank and Sch{\"o}lkopf, Bernhard},
  booktitle = {Advances in Neural Information Processing Systems},
  year      = {2025},
  eprint    = {2506.06039},
  archiveprefix = {arXiv},
  url       = {https://arxiv.org/abs/2506.06039}
}

@article{robins1994ipw,
  title   = {Estimation of Regression Coefficients When Some Regressors Are Not Always Observed},
  author  = {Robins, James M. and Rotnitzky, Andrea and Zhao, Lue Ping},
  journal = {Journal of the American Statistical Association},
  volume  = {89},
  number  = {427},
  pages   = {846--866},
  year    = {1994},
  doi     = {10.1080/01621459.1994.10476818}
}

@article{robins2000msm,
  title   = {Marginal Structural Models and Causal Inference in Epidemiology},
  author  = {Robins, James M. and Hern{\'a}n, Miguel A. and Brumback, Babette},
  journal = {Epidemiology},
  volume  = {11},
  number  = {5},
  pages   = {550--560},
  year    = {2000},
  doi     = {10.1097/00001648-200009000-00011}
}

@article{rosenbaum1983central,
  author  = {Rosenbaum, Paul R. and Rubin, Donald B.},
  title   = {The Central Role of the Propensity Score in Observational Studies for Causal Effects},
  journal = {Biometrika},
  volume  = {70},
  number  = {1},
  pages   = {41--55},
  year    = {1983},
  doi = {10.1093/biomet/70.1.41}
}

@article{rubin1987sir,
  author  = {Rubin, Donald B.},
  title   = {Comment on ``The Calculation of Posterior Distributions by Data Augmentation'' by {M. A. Tanner} and {W. H. Wong}. {A} Noniterative Sampling/Importance Resampling Alternative to the Data Augmentation Algorithm for Creating a Few Imputations When Fractions of Missing Information Are Modest. {The} {SIR} Algorithm},
  journal = {Journal of the American Statistical Association},
  volume  = {82},
  number  = {398},
  pages   = {543--546},
  year    = {1987},
  doi = {10.1080/01621459.1987.10478461}
}

@inproceedings{rubin2022epr,
  title     = {Learning To Retrieve Prompts for In-Context Learning},
  author    = {Rubin, Ohad and Herzig, Jonathan and Berant, Jonathan},
  booktitle = {Proceedings of the 2022 Conference of the North American Chapter of the Association for Computational Linguistics: Human Language Technologies},
  year      = {2022},
  url       = {https://aclanthology.org/2022.naacl-main.191/},
  doi       = {10.18653/v1/2022.naacl-main.191},
  pages     = {2655--2671},
  eprint    = {2112.08633},
  archiveprefix = {arXiv}
}

@inproceedings{shalit2017estimating,
  author    = {Shalit, Uri and Johansson, Fredrik D. and Sontag, David},
  title     = {Estimating Individual Treatment Effect: Generalization Bounds and Algorithms},
  booktitle = {Proceedings of the 34th International Conference on Machine Learning},
  series    = {PMLR},
  volume    = {70},
  pages     = {3076--3085},
  year      = {2017},
  url = {https://proceedings.mlr.press/v70/shalit17a.html}
}

@article{shimodaira2000improving,
  author  = {Shimodaira, Hidetoshi},
  title   = {Improving Predictive Inference under Covariate Shift by Weighting the Log-Likelihood Function},
  journal = {Journal of Statistical Planning and Inference},
  volume  = {90},
  number  = {2},
  pages   = {227--244},
  year    = {2000},
  doi = {10.1016/S0378-3758(00)00115-4}
}

@inproceedings{thomas2024localpfn,
  title     = {Retrieval \& Fine-Tuning for In-Context Tabular Models},
  author    = {Thomas, Valentin and Ma, Junwei and Hosseinzadeh, Rasa and Golestan, Keyvan and Yu, Guangwei and Volkovs, Maksims and Caterini, Anthony},
  booktitle = {Advances in Neural Information Processing Systems},
  year      = {2024},
  volume    = {37},
  doi       = {10.52202/079017-3442},
  eprint    = {2406.05207},
  archiveprefix = {arXiv},
  url       = {https://arxiv.org/abs/2406.05207}
}

@article{wager2018causalforest,
  title   = {Estimation and Inference of Heterogeneous Treatment Effects Using Random Forests},
  author  = {Wager, Stefan and Athey, Susan},
  journal = {Journal of the American Statistical Association},
  volume  = {113},
  number  = {523},
  pages   = {1228--1242},
  year    = {2018},
  doi     = {10.1080/01621459.2017.1319839}
}

@article{wilcoxon1945individual,
  author  = {Wilcoxon, Frank},
  title   = {Individual Comparisons by Ranking Methods},
  journal = {Biometrics Bulletin},
  volume  = {1},
  number  = {6},
  pages   = {80--83},
  year    = {1945},
  doi = {10.2307/3001968}
}

@article{xia2026weightedpfn,
  title   = {Tabular Foundation Models for Weighted Regression and Classification},
  author  = {Xia, Junwen and He, Yan and Kong, Dehan and Lin, Zhenhua},
  journal = {arXiv preprint arXiv:2611.29789},
  year    = {2026},
  url     = {https://arxiv.org/abs/2611.29789}
}

@article{young2026msft,
  title        = {Reevaluating Causal Estimation Methods with Data from a Product Release},
  author       = {Young, Justin and Dillon, Eleanor W.},
  journal      = {arXiv preprint arXiv:2601.11845},
  year         = {2026},
  eprint       = {2601.11845},
  archiveprefix = {arXiv},
  url          = {https://arxiv.org/abs/2601.11845}
}
\bibliographystyle{icml2027}

\newpage
\appendix
\onecolumn

\section{Proofs}
\label{app:proofs}

Throughout, $Q$ is a law on $(X,A,Y)$, $Q_X$ is its covariate marginal, and
$Q_a=Q(X\mid A=a)$. The target covariate law is $R_X$. Expectations without a subscript are under
$Q$. We identify $\mathcal{F}$ with the closed subspace
$\{g(X):g\in\mathcal{F}\}$, write $\Pi$ for projection onto this subspace in $L^2(Q)$, and write $\Pi_a$ for
projection in $L^2(Q_a)$.

\subsection{Proof of Lemma~\ref{lem:pw}}
\label{app:proof-pw}

The observational law is $p(x)e_a(x)p(y\mid x,a)$. For the average treatment effect, sampling
within arm $a$ with weight proportional to $1/e_a(x)$ gives
\[
\frac{p(x)e_a(x)p(y\mid x,a)/e_a(x)}
     {\int p(x')\,dx'}
=
p(x)p(y\mid x,a).
\]
Thus both arms have the population covariate law.

For the average treatment effect on the treated, treated rows receive constant weight, so their
covariate density is $p(x\mid A=1)$. Control rows receive weight proportional to
$e(x)/(1-e(x))$, giving
\[
\frac{p(x)(1-e(x))p(y\mid x,0)e(x)/(1-e(x))}
     {\int p(x')e(x')\,dx'}
=
p(x\mid A=1)p(y\mid x,0).
\]
Thus both arms have the treated covariate law.

Writing the relevant target law as $R_X$, selecting arm $a$ with probability $\pi_a$ gives
\[
P_w(x,a,y)=\pi_a R_X(x)p(y\mid x,a).
\]
Hence $A\perp X$, $P_w(X\mid A=a)=R_X$ in both arms, and the outcome conditional is unchanged.
Overlap ensures that the required weights are finite. Under unconfoundedness,
$p(y\mid x,a)=p(Y(a)\mid x)$. \qed

\subsection{Proof of Proposition~\ref{prop:bias}}
\label{app:proof-bias}

\paragraph{Step 1 (normal equations).}
Let $(\hat g,\hat\tau)$ minimize
$\mathbb{E}[(Y-g(X)-tA)^2]$ over $g\in\mathcal{F}$ and $t\in\mathbb{R}$, and let
$U=Y-\hat g(X)-\hat\tau A$. The first-order conditions give
\[
\mathbb{E}[U\,h(X)]=0\quad\forall h\in\mathcal{F},
\qquad
\mathbb{E}[U\,A]=0.
\]

\paragraph{Step 2 (Frisch--Waugh--Lovell).}
Let $\tilde A=A-\Pi A$. Since $\Pi A\in\mathcal{F}$,
\[
\mathbb{E}[U\tilde A]
=
\mathbb{E}[UA]-\mathbb{E}[U\,\Pi A]
=
0.
\]
Hence
\[
\mathbb{E}[\tilde A Y]
=
\mathbb{E}[\tilde A\,\hat g(X)]
+\hat\tau\,\mathbb{E}[\tilde A A].
\]
The first term is zero because $\tilde A\perp\mathcal{F}$. Moreover,
\[
\mathbb{E}[\tilde A A]
=
\mathbb{E}[\tilde A(\tilde A+\Pi A)]
=
\mathbb{E}[\tilde A^2].
\]
Therefore
\[
\hat\tau
=
\frac{\mathbb{E}[\tilde A Y]}{\mathbb{E}[\tilde A^2]},
\]
which is well defined by the positive-denominator condition in
Proposition~\ref{prop:bias}.

\paragraph{Step 3 (bias identity).}
Write
\[
Y=f(X)+\tau A+\epsilon,
\qquad
\mathbb{E}[\epsilon\mid X,A]=0.
\]
Since $\tilde A$ is a function of $(X,A)$,
$\mathbb{E}[\tilde A\epsilon]=0$, and therefore
\[
\mathbb{E}[\tilde A Y]
=
\mathbb{E}[\tilde A f(X)]
+\tau\mathbb{E}[\tilde A^2].
\]
Because $\Pi f\in\mathcal{F}$,
\[
\mathbb{E}[\tilde A f]
=
\mathbb{E}[\tilde A(f-\Pi f)]
=
\mathbb{E}[\tilde A r].
\]
Dividing by $\mathbb{E}[\tilde A^2]$ gives
\[
\hat\tau-\tau
=
\frac{\mathbb{E}[\tilde A\,r(X)]}
     {\mathbb{E}[\tilde A^2]}.
\]

\paragraph{Step 4 (product bound).}
Let $m_Q(X)=\mathbb{E}[A\mid X]$. For every $h\in\mathcal{F}$,
\[
\mathbb{E}[A\,h(X)]
=
\mathbb{E}[m_Q(X)\,h(X)],
\]
so $\Pi A=\Pi m_Q$. Decompose
\[
\tilde A
=
\bigl(A-m_Q(X)\bigr)
+
\bigl(m_Q(X)-\Pi m_Q(X)\bigr).
\]
The first term has conditional mean zero given $X$, so
\[
\mathbb{E}[(A-m_Q)r(X)]
=
\mathbb{E}\!\left[r(X)\mathbb{E}[A-m_Q\mid X]\right]
=
0.
\]
Consequently,
\[
\mathbb{E}[\tilde A r]
=
\mathbb{E}[(m_Q-\Pi m_Q)r].
\]
Cauchy--Schwarz then gives
\[
|\hat\tau-\tau|
\le
\frac{\|m_Q-\Pi m_Q\|_Q\,\|f-\Pi f\|_Q}
     {\mathbb{E}[\tilde A^2]}.
\]

\paragraph{Step 5 (causal context).}
Under $Q=P_w$, Lemma~\ref{lem:pw} gives $A\perp X$, so $m_Q\equiv\pi$. Since
$\mathcal{F}$ contains constants, $\Pi m_Q=m_Q=\pi$. The bound is therefore zero and the bias
vanishes. Also $\Pi A=\pi$, so $\tilde A=A-\pi$ and
\[
\mathbb{E}[\tilde A^2]=\pi(1-\pi).
\]
\qed

\paragraph{Heterogeneous effects.}
Replace the constant effect by
\[
\mathbb{E}[Y\mid X,A]=f(X)+\tau(X)A,
\qquad
\tau\in L^2(Q_X),
\]
while retaining a single treatment coefficient. Under the causal context,
$Q_X=R_X$, $m_Q\equiv\pi$, and $\tilde A=A-\pi$. Therefore
$\mathbb{E}[\tilde A f(X)]=0$ and
\[
\mathbb{E}[\tilde A\,\tau(X)A]
=
\mathbb{E}_{R_X}[\tau(X)]\,\pi(1-\pi),
\]
because $\mathbb{E}[(A-\pi)A\mid X]=\pi(1-\pi)$. The coefficient is consequently
$\mathbb{E}_{R_X}[\tau(X)]$. The product bound is proved for a constant effect and does not bound
the conditional contrast $\mu_1(x)-\mu_0(x)$.

\subsection{Arm-specific outcome models}
\begin{proposition}[Bias of an approximate T-learner]
\label{prop:t-bias}
A T-learner fits each arm on its own rows. The covariate law of arm $a$ in the context is
\[
Q_a=Q(X\mid A=a),
\]
and the learner returns the best approximation of that arm's outcome surface within
$\mathcal{F}$ (projection $\Pi_a$ in $L^2(Q_a)$),
\[
\hat\mu_a=\Pi_a\mu_a.
\]
It estimates the effect by averaging the difference over the target population,
\begin{equation}
\label{eq:t-est}
\hat\theta_T
=
\mathbb{E}_{R_X}\!\left[\hat\mu_1(X)-\hat\mu_0(X)\right].
\end{equation}
Its bias is the difference between the two arms' fitting errors, each averaged over the target
population,
\begin{equation}
\label{eq:t-identity}
\begin{aligned}
\hat\theta_T-\theta_R
&=\mathbb{E}_{R_X}[\Pi_1\mu_1-\mu_1]\\
&\quad-\mathbb{E}_{R_X}[\Pi_0\mu_0-\mu_0].
\end{aligned}
\end{equation}
Let $h_a$ measure how far arm $a$'s covariate law is from the target law (assuming $R_X\ll Q_a$),
\[
h_a=\frac{dR_X}{dQ_a}.
\]
Then
\begin{equation}
\label{eq:t-bound}
|\hat\theta_T-\theta_R|
\le
\sum_{a=0}^{1}
\underbrace{\|h_a-1\|_{Q_a}}_{\substack{\text{arm vs.}\\ \text{target mismatch}}}
\,
\underbrace{\|\mu_a-\Pi_a\mu_a\|_{Q_a}}_{\substack{\text{arm}\\ \text{misfit}}}.
\end{equation}
Under the ideal causal context, $Q_0=Q_1=R_X$, so $h_a\equiv1$, the first factor is zero, and the
bias is zero.
\end{proposition}

The proof is in Appendix~\ref{app:proof-t-bias}. A T-learner can fit well on its own arm and still
have nonzero average fitting error on the target population. Matching both arms to $R_X$ removes
this bias, but may trade bias for variance by reducing effective sample size. Estimated
propensities, clipping and filtering can prevent exact balance. Query rows outside the context's
support require extrapolation. With heterogeneous effects, the ideal S-learner coefficient recovers
$\mathbb{E}_{R_X}[\tau(X)]$ (Appendix~\ref{app:proof-bias}). Neither result guarantees accurate
conditional effects.

\paragraph{Proof of Proposition~\ref{prop:t-bias}.}
\label{app:proof-t-bias}

Let
\[
\rho_a=\mu_a-\Pi_a\mu_a.
\]
Because constants belong to $\mathcal{F}$, projection orthogonality gives
\[
\mathbb{E}_{Q_a}[\rho_a]=0.
\]
The T-learner bias is
\[
\hat\theta_T-\theta_R
=
-\mathbb{E}_{R_X}[\rho_1(X)]
+\mathbb{E}_{R_X}[\rho_0(X)],
\]
which is the stated identity.

Let $h_a=dR_X/dQ_a$. For each arm,
\[
\mathbb{E}_{R_X}[\rho_a]
=
\mathbb{E}_{Q_a}[h_a\rho_a]
=
\mathbb{E}_{Q_a}[(h_a-1)\rho_a],
\]
where the second equality uses $\mathbb{E}_{Q_a}[\rho_a]=0$. By Cauchy--Schwarz,
\[
\left|\mathbb{E}_{R_X}[\rho_a]\right|
\le
\|h_a-1\|_{Q_a}\,
\|\mu_a-\Pi_a\mu_a\|_{Q_a}.
\]
Applying the triangle inequality across the two arms gives
\[
|\hat\theta_T-\theta_R|
\le
\sum_{a=0}^1
\|h_a-1\|_{Q_a}\,
\|\mu_a-\Pi_a\mu_a\|_{Q_a}.
\]
Under the ideal causal context, $Q_a=R_X$ for both arms, so $h_a=1$ and both bias terms vanish.
\qed

\subsection{Derivation for Remark~\ref{rem:pi}}
\label{app:proof-pi}

Let the context consist of $n=n_{\mathrm{ctx}}$ independent draws from $P_w$, and let
$\hat\tau_n$ be the empirical S-learner coefficient on $A$. Applying
Frisch--Waugh--Lovell to the empirical law and using standard M-estimation asymptotics gives
\[
\sqrt{n}(\hat\tau_n-\hat\tau)
\xrightarrow{d}
\mathcal{N}\!\left(
0,
\frac{\mathbb{E}[\tilde A^2U^2]}
     {\mathbb{E}[\tilde A^2]^2}
\right),
\]
where $U$ is the population residual. Under $P_w$, $\tilde A=A-\pi$. If
$\mathbb{E}[U^2\mid X,A]=\sigma^2$, then
\[
\mathbb{E}[\tilde A^2U^2]
=
\sigma^2\pi(1-\pi),
\]
and hence
\[
\mathrm{Var}(\hat\tau_n)
\approx
\frac{\sigma^2}{n\pi(1-\pi)}.
\]
The function $\pi(1-\pi)$ is maximized at $\pi=1/2$, so this leading term is minimized there. At
$\pi=0.01$, it is about 25 times larger than at $\pi=0.5$ for the same $n$.

For a T-learner, suppose $n\pi$ rows are allocated to the treated fit and $n(1-\pi)$ to the
control fit. If their leading variance contributions are $v_1$ and $v_0$, then
\[
\mathrm{Var}(\hat\theta_T)
\approx
\frac{v_1}{n\pi}
+
\frac{v_0}{n(1-\pi)}.
\]
Differentiating with respect to $\pi$ gives the optimal allocation
\[
\pi^\star
=
\frac{\sqrt{v_1}}
     {\sqrt{v_1}+\sqrt{v_0}},
\]
which equals one half when the two variance contributions are equal.

These derivations assume independent rows from the ideal context law and the stated regularity
conditions. They do not cover sampling with replacement from a finite weighted pool, duplicate
rows, arbitrary heteroskedasticity, or a transformer. \qed

\subsection{Derivation for Remark~\ref{rem:shrink}}
\label{app:proof-shrink}

Under $P_w$, Lemma~\ref{lem:pw} gives $A\perp X$ with $P_w(A=1)=\pi$, and $\mathcal{F}$ contains
constants, so $\Pi A=\pi$ and $\tilde A=A-\pi$. Write
\[
Y=f(X)+\tau A+\epsilon,\qquad \mathbb{E}[\epsilon\mid X,A]=0,
\]
and minimize
\[
\mathbb{E}\big[(Y-g(X)-tA)^2\big]+\frac{\lambda}{n_{\mathrm{ctx}}}\,t^2
\]
over $g\in\mathcal{F}$ and $t\in\mathbb{R}$. For fixed $t$ the best $g$ is
$\Pi(Y-tA)=\Pi f+(\tau-t)\pi$, so the residual is
\[
Y-g(X)-tA=r(X)+(\tau-t)\tilde A+\epsilon,
\]
with $r=f-\Pi f$. Since $\mathbb{E}[\tilde A\mid X]=0$, the three terms are uncorrelated, and the
objective becomes
\[
\mathbb{E}[r^2]+\mathbb{E}[\epsilon^2]+(\tau-t)^2\pi(1-\pi)+\frac{\lambda}{n_{\mathrm{ctx}}}\,t^2 .
\]
Setting the derivative in $t$ to zero gives
\[
\hat\tau=\tau\,\frac{\pi(1-\pi)}{\pi(1-\pi)+\lambda/n_{\mathrm{ctx}}}
=\tau\,\frac{n_{\mathrm{ctx}}\pi(1-\pi)}{n_{\mathrm{ctx}}\pi(1-\pi)+\lambda},
\]
which is \eqref{eq:shrink}. \qed

\section{Experimental details}
\label{app:additional}

\subsection{Benchmark samples}
\label{app:bench}

\paragraph{LaLonde CPS \citep{lalonde1986,dehejia1999}.}
We combine 185 treated job-training participants with 15,992 CPS controls.
The same people appear in each run. We average the estimated effects over
the treated participants and compare with the randomized earnings contrast
of \$1,794. The propensity weights adjust the distribution of controls.
The eight covariates are age, years of schooling, indicators for Black and
Hispanic participants, marriage and lack of a degree, and earnings in 1974 and 1975.

\paragraph{Microsoft product release \citep{young2026msft}.}
The published experimental DR estimates are $0.205$ for the full sample
and $0.210$ for the trimmed sample \citep[Table~F.1]{young2026msft}.
We use the archived full-sample estimate ($0.204555$, SE $0.058668$).
The replication notebook also reports a comparison that restricts both
cohorts to a shared propensity range \citep{microsoft2026replication}.
Our evaluation retains the full experimental cohort and imposes no
propensity restriction on the observational queries.

Following the repository's eligibility rule, we keep continuous outcomes
at or below 44 in both cohorts. This retains all 435{,}170 experimental
devices and excludes 673 of the 445{,}286 observational devices.
Of the 444{,}613 remaining devices, 20{,}130 adopted the update.
For each seed we sample 15{,}000 of these devices without replacement
and give every estimator the same sample. The 4,096-row limit applies
to each model context. Outcome-based selection and differences between
cohorts can affect agreement with the experimental reference. We use the
41 released features covering device specifications, total and browser usage,
engagement, region, application cohort and manufacturer.

\paragraph{Microsoft reference sensitivity.}
We keep all predictions fixed and rescore them at the published estimate
plus or minus 1.96 standard errors. At the lower endpoint ($0.090$),
uniform TabICL has lower mean absolute error than the weighted benchmark
configuration ($0.101$ versus $0.175$). At the upper endpoint ($0.320$),
the weighted configuration has lower error ($0.074$ versus $0.271$).
The ranking at the published reference therefore depends on its value.
These endpoint checks do not give a confidence interval for the error difference.

\paragraph{Pooled Hillstrom visits \citep{hillstrom2008,gentzel2021osrct}.}
We combine both email campaigns and compare visits with the no-email arm. Among 64{,}000
randomized customers the probability $p$ of any email is about $2/3$. The selection procedure
draws a desired assignment with probability $q(x)$ based on purchase history, recency and new
customer status, then retains customers whose observed and desired assignments agree.
For recency and purchase history, let $R_j$ be the zero-based rank in
the original trial divided by $N-1$, with ties broken in file order.
Writing $b$ for the new-customer indicator, we use
\[
q(x)=\operatorname{clip}_{[.001,.999]}\!
\left(\operatorname{logit}^{-1}\{\beta[R_{\rm recency}+R_{\rm history}-1+(1-2b)]\}\right).
\]
The models also receive the men's and women's purchase indicators and
one-hot indicators for spending band, ZIP category and purchase channel. The reported experiment
uses $\beta=3$ and caps each draw at 15{,}000 rows.
The retention probability is $r(x)=p q(x)+(1-p)(1-q(x))$, so the treated share conditional
on $x$ after selection is $p q(x)/r(x)$. At $\beta=0$, $q(x)=1/2$ and retention is constant.
For $\beta=3$, we estimate the trial effect for the expected distribution
of retained customers. We weight each customer in the original randomized
trial by the probability of retention $r_i=r(x_i)$ and normalize within arms:
\[
\hat\theta_{\rm sel} =
\frac{\sum_i r_i a_i y_i}{\sum_i r_i a_i}
-
\frac{\sum_i r_i (1-a_i)y_i}{\sum_i r_i (1-a_i)}.
\]
We use the trial's observed email share for $p$. This gives a reference
of $6.0346$ percentage points, compared with $6.0882$ in the full trial.
The reference weights use the known selection rule and are separate from
the fitted weights used to draw contexts.

\begin{table}[H]
\centering
\caption{Hillstrom sensitivity to the trial reference. We score the same
20 estimates per method against each reference. Errors are mean absolute
errors in percentage points. Each two-sided Wilcoxon test pairs a baseline
with ITFM (TabICL) by seed.}
\label{tab:hillstrom-reference}
\small
\begin{tabular}{lrrrr}
\toprule
& \multicolumn{2}{c}{Full trial (6.09 pp)} & \multicolumn{2}{c}{Selection-adjusted (6.03 pp)}\\
\cmidrule(lr){2-3}\cmidrule(lr){4-5}
Estimator & Error & $p$ & Error & $p$\\
\midrule
Uniform TabICL & 1.16 & .076 & 1.13 & .114\\
TabICL, equal allocation & 1.00 & .216 & .98 & .277\\
H{\'a}jek IPW & 1.63 & .0083 & 1.63 & .011\\
AIPW & 1.58 & .0014 & 1.60 & .0017\\
AIPW (TabICL) & 1.56 & .011 & 1.55 & .015\\
CausalPFN & 1.04 & .105 & 1.08 & .097\\
Causal forest & 1.04 & .097 & 1.05 & .097\\
\midrule
\textbf{ITFM (TabICL)} & \textbf{.73} & --- & \textbf{.75} & ---\\
\bottomrule
\end{tabular}
\end{table}

ITFM with TabICL has the lowest mean error under both references
(Table~\ref{tab:hillstrom-reference}). Under each reference the paired
differences reach $p<.05$ for H{\'a}jek IPW and both AIPW estimators.

\subsection{Estimator implementations}
\label{app:baselines}

\paragraph{Propensity fitting and query folds.}
For each public study and seed $s\in\{0,\ldots,19\}$ we estimate ITFM propensities out of fold
using five shuffled folds with seed $s$. We fit scikit-learn
1.6.1 histogram gradient boosting classifiers with learning rate $0.1$,
at most 300 iterations, $\ell_2$ penalty 1 and seed $s$. Early stopping
uses a 15\% validation split and patience of 15 iterations.
The context S-learners use a separate five-fold shuffle with seed $s+7$.
For each query fold, the other four folds supply the rows, marginal
treatment shares and clipping thresholds. We reuse the out-of-fold
propensities across query folds. A query's treatment can thus inform
propensity fits for other rows, while its outcome never enters its context.
We initialize the context sampler once per seed at $s+99$.

\paragraph{Outcome models.}

We use the released TabICL and TabPFN v2 checkpoints with four ensemble members.
Uniform TabICL draws distinct rows without arm quotas. The equal-allocation
variants sample with replacement. All use five query folds. CausalPFN uses
4,096 nearest neighbors per query. For an ATE, it evaluates up to 2,000
randomly selected queries. For the CPS ATT, CausalPFN and the causal
forest average predicted effects over all 185 treated participants.
The causal forest uses EconML's CausalForestDML \citep{battocchi2019econml}
with 80 trees, logistic regression for treatment and histogram gradient
boosting for the outcome.

Classical AIPW uses the DoubleML interactive regression model \citep{bach2022doubleml}
with histogram gradient boosting for outcome and propensity estimation.
The boosted models in these two baselines use depth at most 3 and up to
40 iterations. The comparison therefore uses different fitting budgets.
AIPW with TabICL uses cross-fitted predictions from a uniform context and clips
estimated propensities to $[0.01,0.99]$. The H{\'a}jek estimator uses
all observations and normalizes uncapped weights separately within each arm.
We use ATT weights on CPS and ATE weights on Microsoft and Hillstrom.
On CPS, DoubleML uses its ATTE score and TabICL-based AIPW uses the ATT score.

\begin{table}[H]
\centering
\caption{Mean estimated effects over 20 paired seeds with 4,096 context rows
and equal allocation. CPS uses dollars and Hillstrom uses percentage points.}
\label{tab:allsigns}
\small
\begin{tabular}{llrrr}
\toprule
Model & Study & Reference & Without IPW & With IPW\\
\midrule
TabICL & CPS & $+1{,}794$ & $+1{,}134$ & $+1{,}812$\\
 & Microsoft DR & $+0.205$ & $+0.291$ & $+0.256$\\
 & Hillstrom pooled & $+6.03$ & $+5.68$ & $+6.03$\\
\midrule
TabPFN v2 & CPS & $+1{,}794$ & $-428$ & $+1{,}485$\\
 & Microsoft DR & $+0.205$ & $-0.122$ & $+0.056$\\
 & Hillstrom pooled & $+6.03$ & $+6.30$ & $+6.29$\\
\bottomrule
\end{tabular}
\end{table}

\subsection{Direct weighting and differences in context means}
\label{app:matched-direct}
To isolate the contribution of outcome prediction, we reconstruct the
ITFM context used by TabICL for each seed and query fold. We compare two
estimators that use the same context construction without fitting an
outcome model. The \emph{context difference} subtracts the mean control
outcome from the mean treated outcome in the 4,096 sampled slots, counting
repeated rows each time. The \emph{matched H{\'a}jek} contrast replaces
these sample means with their expectations over the draw. For eligible
pool $P$ and clipped weights $w_i$ it equals
\[
\frac{\sum_{i\in P} a_i w_i y_i}{\sum_{i\in P} a_i w_i}
-
\frac{\sum_{i\in P} (1-a_i) w_i y_i}{\sum_{i\in P} (1-a_i) w_i}.
\]
Both contrasts use the same fold-specific clipping thresholds and
eligibility rule as TabICL. We average fold estimates in proportion to the
number of target queries, counting only treated queries for CPS.
The full-sample H{\'a}jek estimator in Table~\ref{tab:main} instead uses
all rows and uncapped weights. The matched comparison isolates the
prediction step under a shared sampling rule. It does not establish that
the eligible pool and query population have identical covariate distributions.

\begin{table}[H]
\centering
\caption{Direct outcome contrasts and TabICL under the same sampling rule.
Entries give mean absolute error $\pm$ SD over 20 seeds. Each $p$ compares
a direct contrast with TabICL using a two-sided paired Wilcoxon test.}
\label{tab:matched-direct}
\small
\setlength{\tabcolsep}{4pt}
\begin{tabular}{lrrrrr}
\toprule
& \multicolumn{2}{c}{Context difference} & \multicolumn{2}{c}{Matched H{\'a}jek} & ITFM (TabICL)\\
\cmidrule(lr){2-3}\cmidrule(lr){4-5}
Study & Error & $p$ & Error & $p$ & Error\\
\midrule
CPS (\$) & \pmsd{1,202}{228} & $<.001$ & \pmsd{1,209}{186} & $<.001$ & \pmsd{151}{114}\\
Microsoft DR & \pmsd{.246}{.157} & $<.001$ & \pmsd{.206}{.167} & .002 & \pmsd{.084}{.055}\\
Hillstrom (pp) & \pmsd{.96}{.59} & .154 & \pmsd{1.02}{.67} & .070 & \pmsd{.75}{.53}\\
\bottomrule
\end{tabular}
\end{table}

\subsection{Balance and diversity of sampled contexts}
\label{app:context-diversity}

We reconstruct the 4,096 context slots for each query fold using the
original sampling seeds. For feature $j$, we divide the absolute difference
between treated and control context means by
$\sqrt{(s_{1j}^2+s_{0j}^2)/2}$, where $s_{aj}^2$ is the empirical
variance in arm $a$ of the candidate pool before filtering or sampling.
We keep this denominator fixed across draws, omit features with zero
denominator and average over the remaining features. Repeated rows
contribute once per slot. We average each diagnostic over the five folds
within a seed and then over 20 seeds.

Let $c_i$ count the appearances of source row $i$ in one context.
For each arm $a$ we report the distinct count $D_a$ and the effective
sample size of the realized draw,
\[
D_a=\sum_{i:a_i=a}\mathbf{1}\{c_i>0\},\qquad
\mathrm{ESS}_a=\frac{(\sum_{i:a_i=a}c_i)^2}{\sum_{i:a_i=a}c_i^2}.
\]
If every distinct row appears equally often, $\mathrm{ESS}_a=D_a$.
Uneven repetition lowers the effective count. This quantity describes
concentration within a context and does not measure the number of
independent trials.

\begin{table}[H]
\centering
\caption{Context composition by treatment arm. Counts are rounded averages.
The first two draws per study isolate IPW at equal allocation without filtering.
The last two use the same filtered pool and weights, with either equal arm
counts or a single pooled draw.}
\label{tab:context-diversity}
\small
\setlength{\tabcolsep}{4pt}
\begin{tabular}{llrrrrrr}
\toprule
& & \multicolumn{3}{c}{Treated} & \multicolumn{3}{c}{Control}\\
\cmidrule(lr){3-5}\cmidrule(lr){6-8}
Study & Draw & Slots & Distinct & ESS & Slots & Distinct & ESS\\
\midrule
CPS & Without IPW & 2,048 & 148 & 138 & 2,048 & 1,893 & 1,767\\
& With IPW & 2,048 & 148 & 138 & 2,048 & 837 & 413\\
& Filtered, equal & 2,048 & 144 & 134 & 2,048 & 765 & 383\\
& Filtered, pooled & 3,133 & 144 & 138 & 963 & 498 & 317\\
\midrule
Microsoft & Without IPW & 2,048 & 527 & 426 & 2,048 & 1,875 & 1,738\\
& With IPW & 2,048 & 488 & 255 & 2,048 & 1,874 & 1,737\\
& Filtered, equal & 2,048 & 488 & 256 & 2,048 & 1,874 & 1,735\\
& Filtered, pooled & 210 & 155 & 121 & 3,886 & 3,292 & 2,897\\
\midrule
Hillstrom & Without IPW & 2,048 & 1,807 & 1,629 & 2,048 & 1,603 & 1,354\\
& With IPW & 2,048 & 1,619 & 1,258 & 2,048 & 964 & 390\\
& Filtered, equal & 2,048 & 1,441 & 1,014 & 2,048 & 999 & 406\\
& Filtered, pooled & 2,699 & 1,765 & 1,156 & 1,397 & 760 & 369\\
\bottomrule
\end{tabular}
\end{table}

On CPS, the ATT weights leave treated sampling probabilities unchanged.
The loss of diversity occurs among controls. On Microsoft, equal allocation
increases the number of distinct treated devices from 155 to 488 relative
to the pooled draw, while the treated ESS increases from 121 to 256
(Table~\ref{tab:context-diversity}).

\subsection{Optional overlap filter}
\label{app:filter}
In the causal benchmark comparison, we restrict the context pool for each
query fold to rows satisfying
\[
\hat e(x)\ge 0.05\,\hat p_1,\qquad
1-\hat e(x)\ge 0.05\,\hat p_0 .
\]
Here $\hat p_a$ is the share of arm $a$ in the other four folds before filtering.
The rule leaves the query population unchanged. On average it retains 37\% of
CPS rows and 99.5\% of Microsoft rows. Removing it reduces mean error on CPS
and increases it on Microsoft and Hillstrom. We find little evidence of a
consistent benefit across these studies.

\begin{table}[H]
\centering
\caption{Sensitivity to the optional overlap filter. Both draws use TabICL,
within-arm IPW and equal allocation with replacement. Entries give mean
absolute effect error $\pm$ SD over 20 paired seeds at 4,096 rows.}
\label{tab:filter}
\small
\begin{tabular}{lrrr}
\toprule
Study & Without filter & With filter & Paired $p$\\
\midrule
CPS (\$) & \pmsd{128}{100} & \pmsd{151}{114} & .756\\
Microsoft DR & \pmsd{.087}{.051} & \pmsd{.084}{.055} & .722\\
Hillstrom (pp) & \pmsd{.87}{.82} & \pmsd{.75}{.53} & .674\\
\bottomrule
\end{tabular}
\end{table}

\subsection{Synthetic experiments}
\label{app:rare}

\paragraph{Confounding sweep in Table~\ref{tab:synthetic}.}
We generate 60 independent standard normal covariates and compute
\[
u(x)=\sum_{j=1}^{10}\tanh(x_j)+\tfrac12\sum_{j=1}^{5}x_{9+2j}x_{10+2j},
\qquad s(x)=\frac{u(x)-\bar u}{\mathrm{sd}(u)}.
\]
We standardize within each pool using the population standard deviation
and solve for the intercept giving a mean assignment probability of 0.05.
The baseline is $+4s(x)$ or $-4s(x)$. We add a
constant treatment effect of $0.35$ and Gaussian noise with standard deviation
$3.5$ to the signed baseline. Each combination of three assignment strengths,
two baseline directions and two pool sizes uses 20 seeds. We compare four
TabICL draws with cross-fitting, for 960 fits in total. The two equal-allocation
draws sample with replacement. The other two draws sample uniformly without
replacement or from a pooled distribution with stabilized weights and filtering.
The baseline directions use separate simulated samples. At 100,000 rows, the
pooled weighted errors for higher and lower baselines are $0.847$ and $0.770$
at $\gamma=1$, and $1.495$ and $1.585$ at $\gamma=2$. The corresponding weighted
equal-allocation errors are $1.029$, $1.082$, $1.875$ and $1.883$.

\subsection{Paired treatment experiment}
\label{app:dag}
For each of 20 seeds we generate ten independent standard normal features $Z_1,\ldots,Z_{10}$.
Set $B=\mathbb{I}\{(Z_1\geq0)=(Z_2\geq0)\}$. In the explicit representation we replace
$Z_1$ by $B$. In the interaction representation we retain all ten features. The outcome and
assignment draws use shared uniforms across representations, strengths and effect signs.
We randomly split each sample into 12{,}000 training and 3{,}000 query rows. Table~\ref{tab:rawdag}
checks the raw contrasts before any model is fitted.

\begin{table}[H]
\centering
\caption{Analytical and measured raw contrasts in percentage points. Each measured entry averages
20 samples. Each row uses the same underlying values of the covariates as the other rows.
The model sees only the training rows as potential context examples.}
\label{tab:rawdag}
\small
\begin{tabular}{rrrrrrr}
\toprule
&\multicolumn{3}{c}{$\tau=+10$ pp}&\multicolumn{3}{c}{$\tau=-10$ pp}\\
\cmidrule(lr){2-4}\cmidrule(lr){5-7}
$d$ & Expected & All rows & Training & Expected & All rows & Training\\
\midrule
$-.30$ & $34$ & $34.00$ & $34.04$ & $14$ & $14.10$ & $14.15$\\
$-.15$ & $22$ & $22.01$ & $22.13$ & $2$ & $2.11$ & $2.25$\\
$0$    & $10$ & $9.97$ & $10.06$ & $-10$ & $-9.96$ & $-9.86$\\
$.15$ & $-2$ & $-1.95$ & $-1.78$ & $-22$ & $-21.92$ & $-21.75$\\
$.30$ & $-14$ & $-13.96$ & $-13.86$ & $-34$ & $-33.92$ & $-33.85$\\
\bottomrule
\end{tabular}
\end{table}

Within the training split we estimate propensities using five-fold cross-fitting. Each context
uses replacement, equal arm sizes, no overlap filter and the same sampling seed across variants.
We clip weights at the within-arm 99th percentile. For $d\ne 0$, the two possible oracle
weights in each arm have positive mass well above 1\% in the population. For each context the
frozen classifier predicts the recovery probability with and without treatment for each held-out patient.
We average their differences. Each backbone uses four ensemble members. The design comprises
$20\times5\times2\times2\times2\times2\times3=4{,}800$ fits, counting seeds, assignment
strengths, representations, effect signs, budgets, models and sampling rules.

We group directions by the sign of $d\tau$. Positive products give opposing selection bias,
negative products reinforce the effect and $d=0$ gives randomized treatment.
We average absolute error over the two matched signs within seed before comparing errors.
For the signed means in Table~\ref{tab:offersigns}, we average estimates
across seeds separately for each true effect.

\begin{table}[H]
\centering
\caption{Correct effect direction by seed for Table~\ref{tab:offersigns}.
Each cell counts estimates with $\hat\theta\tau>0$ among the same 20 seeds
at 4,096 rows under strong opposing selection. Both effect directions
use the interaction representation.}
\label{tab:offer-frequency}
\small
\setlength{\tabcolsep}{3pt}
\begin{tabular}{lrrr}
\toprule
Model & Truth (pp) & Uniform & Fitted IPW\\
\midrule
TabICL & $+10$ & 6/20 & 20/20\\
       & $-10$ & 3/20 & 20/20\\
TabPFN v2 & $+10$ & 11/20 & 20/20\\
          & $-10$ & 9/20 & 20/20\\
\bottomrule
\end{tabular}
\end{table}

Under strong opposing selection with the interaction, fitted IPW lowers
mean absolute error at both context sizes. When illness severity is explicit
at 512 rows, fitted IPW raises mean absolute error for both models
(Table~\ref{tab:dagmodels}).
\begin{table}[H]
\centering
\caption{Mean absolute effect error in percentage points under opposing
selection at $|d|=.30$, averaged over 20 seeds and both effect directions.}
\label{tab:dagmodels}
\small
\begin{tabular}{llrrrr}
\toprule
Model & Risk & Rows & Uniform within arm & Fitted & Oracle\\
\midrule
TabICL & Explicit & 512 & 4.02 & 4.39 & 3.59\\
 & Interaction & 512 & 21.09 & 6.28 & 4.32\\
 & Explicit & 4,096 & 1.92 & 1.35 & 1.84\\
 & Interaction & 4,096 & 12.77 & 5.24 & 2.68\\
\midrule
TabPFN v2 & Explicit & 512 & 4.37 & 5.14 & 4.15\\
 & Interaction & 512 & 18.13 & 7.69 & 5.33\\
 & Explicit & 4,096 & 2.33 & 2.33 & 2.32\\
 & Interaction & 4,096 & 10.27 & 4.13 & 2.67\\
\bottomrule
\end{tabular}
\end{table}

\begin{table}[H]
\centering
\caption{Other selection strengths and directions. Errors are mean absolute errors in pp.
Wins count seeds with lower error under fitted IPW than under uniform sampling within arms,
averaging the two effect directions within each seed.}
\label{tab:dagother}
\small
\setlength{\tabcolsep}{4pt}
\begin{tabular}{llrrrrr}
\toprule
Model & Risk & Rows & Uniform & Fitted & Oracle & Wins / 20\\
\midrule
\multicolumn{7}{l}{\emph{Randomized}, $|d|=0.00$}\\
TabICL & Explicit & 512 & 4.52 & 4.88 & 4.52 & 8\\
 & Interaction & 512 & 5.12 & 4.93 & 5.12 & 11\\
 & Explicit & 4,096 & 1.33 & 1.20 & 1.33 & 10\\
 & Interaction & 4,096 & 1.11 & 1.10 & 1.11 & 10\\
TabPFN v2 & Explicit & 512 & 5.03 & 5.47 & 5.03 & 6\\
 & Interaction & 512 & 6.04 & 5.76 & 6.04 & 10\\
 & Explicit & 4,096 & 1.56 & 1.74 & 1.56 & 10\\
 & Interaction & 4,096 & 1.75 & 1.59 & 1.75 & 12\\
\midrule
\multicolumn{7}{l}{\emph{Reinforcing}, $|d|=0.15$}\\
TabICL & Explicit & 512 & 3.84 & 4.78 & 4.94 & 7\\
 & Interaction & 512 & 9.75 & 4.30 & 5.10 & 18\\
 & Explicit & 4,096 & 1.59 & 1.56 & 1.39 & 12\\
 & Interaction & 4,096 & 5.32 & 2.36 & 1.31 & 20\\
TabPFN v2 & Explicit & 512 & 4.26 & 4.85 & 5.38 & 7\\
 & Interaction & 512 & 8.13 & 3.72 & 6.55 & 17\\
 & Explicit & 4,096 & 1.65 & 1.72 & 1.75 & 9\\
 & Interaction & 4,096 & 3.23 & 2.01 & 1.86 & 16\\
\midrule
\multicolumn{7}{l}{\emph{Opposing}, $|d|=0.15$}\\
TabICL & Explicit & 512 & 3.99 & 4.49 & 4.16 & 8\\
 & Interaction & 512 & 9.74 & 5.99 & 4.55 & 18\\
 & Explicit & 4,096 & 1.55 & 1.35 & 1.24 & 10\\
 & Interaction & 4,096 & 6.08 & 3.29 & 1.36 & 19\\
TabPFN v2 & Explicit & 512 & 3.94 & 4.80 & 4.34 & 7\\
 & Interaction & 512 & 9.44 & 7.95 & 4.98 & 15\\
 & Explicit & 4,096 & 2.02 & 1.89 & 1.56 & 8\\
 & Interaction & 4,096 & 6.07 & 3.97 & 1.77 & 19\\
\midrule
\multicolumn{7}{l}{\emph{Reinforcing}, $|d|=0.30$}\\
TabICL & Explicit & 512 & 3.62 & 3.32 & 4.99 & 10\\
 & Interaction & 512 & 21.47 & 3.41 & 5.28 & 20\\
 & Explicit & 4,096 & 1.73 & 1.25 & 1.75 & 14\\
 & Interaction & 4,096 & 12.78 & 4.09 & 2.34 & 20\\
TabPFN v2 & Explicit & 512 & 4.22 & 3.87 & 5.57 & 11\\
 & Interaction & 512 & 20.05 & 3.50 & 6.29 & 20\\
 & Explicit & 4,096 & 1.60 & 1.75 & 1.94 & 9\\
 & Interaction & 4,096 & 7.49 & 3.24 & 1.91 & 20\\
\bottomrule
\end{tabular}
\end{table}

\end{document}